\documentclass[conference]{IEEEtran}
\IEEEoverridecommandlockouts

\usepackage{cite}
\usepackage{amsmath,amssymb}
\usepackage{graphicx}
\usepackage{booktabs}
\usepackage{array}
\usepackage{textcomp}
\usepackage{xcolor}
\usepackage{url}
\graphicspath{{kk/}}

\begin{document}
	
	\title{Report-Derived Pseudo-Labels for MRI-Only Knee Abnormality Classification Under Extreme Label Scarcity: An Exploratory Study}
	
	\author{\IEEEauthorblockN{Hardik Runwal, Aaryan Utekar, and Aadi Subramanya}
		\IEEEauthorblockA{Manipal Institute of Technology, Manipal, India}}

	\maketitle
	
	\begin{abstract}
		Verified annotations for knee MRI are scarce, while radiology reports provide a potential source of weak supervision. We study MRI-only inference for anterior cruciate ligament (ACL) injury, medial meniscus tear, and joint effusion using the RSNA Knee Abnormalities Detection data, where 58 of 4{,}407 studies have verified labels. A rule-based extractor produced filtered report-derived labels for up to 1{,}609 additional studies; reports were not used as model input. Across repeated study-level three-fold cross-validation, the verified-only ResNet18 baseline achieved fold-run mean macro ROC-AUC $0.567\pm0.100$, while the strongest single-seed configuration achieved $0.806\pm0.083$ and a three-seed ensemble achieved $0.834\pm0.068$. The pooled out-of-fold comparison between the full pseudo-label configuration and a verified-only control matched for optimizer steps was $+0.106$ macro AUC (95\% bootstrap interval $[0.039,0.176]$). The largest resolved ablation change was the ImageNet transfer-learning configuration, which also changed input-channel handling and normalization. Soft weighting and noisy-student filtering showed no resolvable improvement. These are exploratory internal-validation results: the filter was informed by errors in an 18-study audit that overlaps the cross-validation population, only 58 studies were verified, and patient-level independence could not be confirmed. Independent validation is required before drawing generalizable or clinical conclusions.
\end{abstract}
	
	
	\section{Introduction}
	Magnetic resonance imaging (MRI) is the principal modality for assessing internal knee derangement, and automated detection of ligament, meniscal and effusion findings could support triage and quality assurance. Supervised deep learning, however, depends on expert-verified labels, which are expensive to produce. Large clinical archives usually contain a free-text report for every study, making reports a plentiful but noisy source of supervision.
	
	In an initial experiment with a deliberately simple classifier we found that, when verified labels are extremely scarce, report-derived pseudo-labels appeared to help only until the baseline was given the same number of optimizer updates; a step-matched verified-only control erased most of the apparent gain, and ACL and meniscus discrimination stayed close to chance. That result left open whether the weak signal reflected the supervision or the weakness of the model. This paper therefore asks a follow-up question: \emph{once the image model is made reasonably strong, do report-derived pseudo-labels still add value over verified labels alone, and which design choices matter?}
	
	We study three clinically distinct findings, ACL injury, medial meniscus tear and joint effusion, in the RSNA Knee Abnormalities Detection dataset \cite{rsna_knee}, where only 58 of 4{,}407 studies have verified labels for these findings while every study has a report. Our contributions are:
	\begin{enumerate}
		\item a rule-based, multilingual report-to-label extractor with explicit negation, uncertainty and abstention, together with a conservative ambiguity filter;
		\item an exploratory ablation sequence from a simple baseline to a stronger MRI-only model, with the tested variants and their limitations reported transparently;
		\item repeated study-level cross-validation with paired comparisons, bootstrap intervals and optimizer-step-matched controls, while explicitly acknowledging that patient-level independence and an untouched test set are unavailable; and
		\item an explicit account of which gains survive the controls and of the degrees of freedom in the design.
	\end{enumerate}
	We do not propose a new architecture and make no claim of clinical diagnostic performance.
	
	\section{Related Work}
	\textbf{Knee MRI deep learning.} MRNet \cite{bien2018mrnet} trained convolutional networks on multi-plane knee MRI to detect abnormalities, ACL tears and meniscal tears from expert-labeled examinations. Our setting differs in having a far smaller verified set and in using report-derived supervision.
	
	\textbf{Report-derived labels.} Radiology reports have been mined to label large image collections, including ChestX-ray8 \cite{wang2017chestxray8} and CheXpert, whose labeler distinguishes positive, negative and uncertain mentions \cite{irvin2019chexpert}. Transformer-based labelers such as CheXbert further improve extraction quality \cite{smit2020chexbert}. We follow the positive/negative/uncertain distinction with transparent rules, because no labeled reports are available on which to train a statistical extractor.
	
	\textbf{Weak supervision, pseudo-labels and noisy labels.} Programmatic labeling frameworks combine noisy sources into training labels \cite{ratner2017snorkel}, and pseudo-labeling \cite{lee2013pseudo} and noisy-student self-training \cite{xie2020noisystudent} use model predictions or teacher agreement to expand training sets. A substantial literature studies learning with noisy labels \cite{natarajan2013noisy}. Our filtering step is a simple abstention policy; we additionally test down-weighted soft targets and a teacher-agreement filter.
	
	\textbf{Transfer learning, pooling and ensembling.} ImageNet pretraining \cite{deng2009imagenet} is common in medical imaging, although its benefit varies with architecture and task \cite{raghu2019transfusion}. Attention-based pooling over instances \cite{ilse2018attention} replaces uniform averaging over slices, and deep ensembles \cite{lakshminarayanan2017ensembles} reduce variance. With few evaluation samples, cross-validation estimates carry large error bars \cite{varoquaux2018cv}, a point central to the interpretation of our results.
	
	\section{Dataset and Problem Formulation}
	\subsection{Data}
	The dataset contains 4{,}407 knee MRI studies comprising 24{,}371 DICOM series in sagittal, coronal and axial planes, each with a radiology report. For the three selected findings, 58 studies have fully observed verified binary labels (ACL positive in 24, medial meniscus in 26, effusion in 35). The remaining 4{,}349 studies have no verified label for these findings.
	
	\subsection{Task}
	For a study $X_i$ the model outputs three independent scores
	\begin{equation}
		\hat{\mathbf y}_i=\big[P(\mathrm{ACL}\mid X_i),\,P(\mathrm{MM}\mid X_i),\,P(\mathrm{Eff}\mid X_i)\big],
	\end{equation}
	which are uncalibrated model outputs in $[0,1]$ and not clinical probabilities. Labels may be missing for pseudo-labeled studies; a missing label is never treated as negative.
	
	\section{Methodology}
	\subsection{Report-Derived Labels}
	Reports contain multiple languages, abbreviations, negation and hedging. The extractor first normalizes text (Unicode decomposition, accent removal, lower-casing) and splits it into short segments at sentence delimiters. For each finding, curated regular-expression sets define positive, negative and uncertain expressions in English, Spanish and French. Segments are classified with a fixed precedence: uncertainty first, then conflict, negative and positive, with a generic negation cue downgrading a positive match to uncertain. A study-level label is 1 (positive), 0 (negative) or missing when evidence is absent, uncertain or contradictory. The base rule dictionary was fixed before the audit and was not changed afterwards. However, the conservative ambiguity filter was designed after inspecting audit disagreements, so the audit is not an independent evaluation of that filter (Section~\ref{sec:limits}).
	
	The verified studies were randomly split into a 40-study development subset and an 18-study audit subset. Table~\ref{tab:audit} reports extraction quality on the audit subset. These estimates rest on very few cases and do not establish that extraction is error-free.
	
	\begin{table}[t]
		\caption{Extractor quality on the 18-study audit subset}
		\label{tab:audit}
		\centering
		\footnotesize
		\begin{tabular}{lcc}
			\toprule
			Finding & Positive precision & Coverage \\
			\midrule
			ACL & 83.3\% & 44.4\% \\
			Medial meniscus & 100\% & 22.2\% \\
			Effusion & 66.7\% & 55.6\% \\
			\bottomrule
		\end{tabular}
	\end{table}
	
	Applied to the 4{,}349 studies without verified labels, the extractor yielded at least one candidate label for 1{,}796 studies (720 with one label, 576 with two, 500 with three).
	
	\subsection{Conservative Pseudo-Label Filtering}
	Four of the audited extractions disagreed with verified labels: one involved an interstitial ACL tear and three involved mild effusion. Motivated by these cases, we defined a filter that changes ambiguous \emph{positive} pseudo-labels to unknown: ACL positives whose evidence mentions interstitial or intrasubstance injury, and effusion positives described as mild, minimal, trace, small or their Spanish and French equivalents. The filter removed 561 individual labels (7 ACL, 554 effusion); 187 studies lost all labels, leaving a pool of 1{,}609 candidate studies. Medial meniscus labels were not modified. Table~\ref{tab:pseudo} lists the label composition of a 500-study subset of this pool that was used in the baseline experiments. \textbf{Because this policy was designed after inspecting audit-subset errors, those studies cannot serve as an independent evaluation of it.}
	
	\begin{table}[t]
		\caption{Label composition of the 500-study pseudo-labeled subset (original / filtered)}
		\label{tab:pseudo}
		\centering
		\footnotesize
		\begin{tabular}{lccc}
			\toprule
			Finding & Positive & Negative & Unknown \\
			\midrule
			ACL & 103 / 102 & 177 / 177 & 220 / 221 \\
			Medial meniscus & 244 / 244 & 100 / 100 & 156 / 156 \\
			Effusion & 234 / 120 & 124 / 124 & 142 / 256 \\
			\bottomrule
		\end{tabular}
	\end{table}
	
	\subsection{MRI Preprocessing}
	One series is selected per study using acquisition metadata only: a priority score adds 4 for sagittal plane, 2 for fluid-sensitive and 1 for fat-suppressed sequences, with ties broken by series identifier. Slices are ordered geometrically from the DICOM position. Each slice is rescaled with the DICOM slope and intercept, inverted if MONOCHROME1, clipped at the 1st and 99th intensity percentiles, min-max normalized and bilinearly resized to $224\times224$. Tensors are cached in half precision. Two slice-sampling schemes are used. The \emph{uniform} scheme of the baseline samples eight slices evenly across the full ordered series. The \emph{central} scheme caches 16 slices evenly spaced within the central 60\% of the ordered series; eight-slice models use every second cached slice. The central fraction was fixed a priori and not tuned. The central cache covered 1{,}667 studies (2.49~GiB) without decoding failures.
	
	\subsection{Baseline Model}
	The baseline is a ResNet18 \cite{he2016resnet} with a single-channel first convolution and random initialization that encodes each slice independently with shared weights. The 512-dimensional slice features are averaged over slices and passed to a linear layer producing three logits. Training uses binary cross-entropy with a mask so that only observed labels contribute, normalized by the number of observed labels in the batch. No class weighting is used.
	
	\subsection{Ablation Ladder}
	Table~\ref{tab:ladder} defines the fixed-order ablation ladder. Each rung changes one component relative to the previous one, so the comparisons are cumulative rather than factorial.
	
	\begin{table*}[t]
		\caption{Configurations. Rows V--V$_{sm}$ are the baselines; C8-M to ALL-ens form the cumulative ladder; the last three are controls and pseudo-label variants. ``Steps'' is the number of optimizer updates in 6 epochs (V$_{sm}$ and ALL-V: matched to the stated comparator).}
		\label{tab:ladder}
		\centering
		\footnotesize
		\begin{tabular}{llllllc}
			\toprule
			ID & Slices & Pooling & Init. & Aug. & Training data & Steps \\
			\midrule
			V & 8 uniform & mean & random & no & verified only & $\approx$30 \\
			O & 8 uniform & mean & random & no & verified + 500 original PL & 408 \\
			F & 8 uniform & mean & random & no & verified + 500 filtered PL & 408 \\
			V$_{sm}$ & 8 uniform & mean & random & no & verified only (matched to F) & 410 \\
			\midrule
			C8-M & 8 central & mean & random & no & verified + 500 filtered PL & 408 \\
			C8-A & 8 central & attention & random & no & verified + 500 filtered PL & 408 \\
			C16-A & 16 central & attention & random & no & verified + 500 filtered PL & 408 \\
			C16-P & 16 central & attention & ImageNet & no & verified + 500 filtered PL & 408 \\
			C16-PA & 16 central & attention & ImageNet & yes & verified + 500 filtered PL & 408 \\
			ALL & 16 central & attention & ImageNet & yes & verified + 1{,}609 filtered PL & 1{,}236 \\
			ALL-ens & 16 central & attention & ImageNet & yes & as ALL, mean of 3 seeds & 3$\times$1{,}236 \\
			\midrule
			ALL-V & 16 central & attention & ImageNet & yes & verified only (matched to ALL) & 1{,}240 \\
			ALL-soft & 16 central & attention & ImageNet & yes & verified + 1{,}609 soft/weighted PL & 1{,}236 \\
			ALL-NS & 16 central & attention & ImageNet & yes & verified + teacher-filtered PL & 1{,}236 \\
			\bottomrule
		\end{tabular}
	\end{table*}
	
	\textbf{Attention pooling.} Slice features $\mathbf f_s$ are pooled with gated attention weights $a_s=\mathrm{softmax}_s\big(\mathbf w^\top\tanh(V\mathbf f_s)\big)$ with a 128-unit hidden layer, and $\mathbf z=\sum_s a_s\mathbf f_s$. The output layer $\mathbf w$ is zero-initialized so the module starts as exact mean pooling.
	
	\textbf{ImageNet initialization.} The single-channel slice is replicated to three channels and normalized with ImageNet statistics, and all encoder weights are initialized from ImageNet-trained ResNet18 weights.
	
	\textbf{Augmentation.} During training only, on the GPU, one random transform per study is applied identically to all its slices: rotation up to $\pm8^\circ$, isotropic scaling up to $\pm8\%$, translation up to $\pm12\%$ of the normalized image coordinate range, contrast scaling up to $\pm15\%$, brightness shift up to $\pm0.04$ and Gaussian noise with standard deviation 0.01. No flips are used, to avoid changing medial/lateral anatomy. Strengths were fixed a priori.
	
	\textbf{Full pseudo-label set and ensemble.} ALL trains on the verified training studies plus all 1{,}609 filtered pseudo-labeled studies (500 of which are the baseline subset), for the same six epochs, i.e., 1{,}236 steps. ALL-ens averages the held-out predictions of three seeds trained on identical data; it reduces variance but not bias and costs three times the compute. The ``ALL'' rows in the results are the first seed only.
	
	\textbf{Controls and pseudo-label variants.} ALL-V uses the ALL architecture, trains on the verified training studies only and runs for 248 epochs (1{,}240 steps) to match ALL. ALL-soft replaces hard pseudo-labels by targets 0.9 and 0.1 and gives pseudo-labeled studies a loss weight of 0.5. ALL-NS is a noisy-student variant: for each fold the teacher is the three-seed ALL ensemble trained on that fold's training split only; a pseudo-label is kept only where the teacher's prediction ($p>0.5$) agrees with it, and its target is the average of the pseudo-label and the teacher probability. Soft-label values, weights and the agreement rule were fixed a priori.
	
	\section{Experimental Protocol}
	\subsection{Optimization and Hardware}
	All models were trained with AdamW \cite{loshchilov2019adamw} (learning rate $10^{-4}$, weight decay $10^{-4}$), batches of 8 studies, gradient-norm clipping at 1.0 and FP16 mixed precision \cite{micikevicius2018mixed} in PyTorch \cite{paszke2019pytorch} on an NVIDIA T4 GPU. All configurations use six epochs except the step-matched controls. No hyper-parameters were tuned. The recorded experiments took about 288 minutes on an NVIDIA T4 GPU.
	
	\subsection{Cross-Validation}
	The 58 verified studies were partitioned at study level into three folds, repeated three times with different partitions (nine held-out runs per configuration). Each partition was chosen by a seeded search for balanced fold sizes and at least two positives and two negatives of every label per fold. Partitions are identical across all configurations (assignment hash \texttt{bb6ad1db18ae334f}), and within a fold all configurations share the seed schedule, enabling paired comparison. Pseudo-labeled studies come only from studies without verified labels and are used for training only. Automated assertions verified, for every run, that training and held-out studies and series were disjoint and that no report text entered any training frame. Patient and site identifiers are unavailable, so patient-level independence could not be verified.
	
	\subsection{Metrics and Statistics}
	The primary metric is macro-averaged ROC-AUC, the mean of the three per-label AUCs, computed on each held-out fold from the \emph{final-epoch} model; no checkpoint was selected using held-out data. We report (i) mean $\pm$ SD (sample SD) over the nine fold-runs, (ii) AUC of out-of-fold predictions pooled across folds within each repeat, summarized as mean $\pm$ SD over the three repeats, (iii) paired per-run differences for 12 paired comparisons selected for reporting, and (iv) 95\% percentile bootstrap intervals from 1{,}000 study-level resamples of the pooled out-of-fold predictions, averaged over repeats, with the same resample used for all configurations. Fold-runs and repeats share data, so the SDs are descriptive and understate uncertainty. We report no $p$-values and apply no multiplicity correction.
	
	\section{Results}
	\subsection{Overall Performance}
\begin{figure*}[t]
		\centering
		\includegraphics[width=0.88\textwidth]{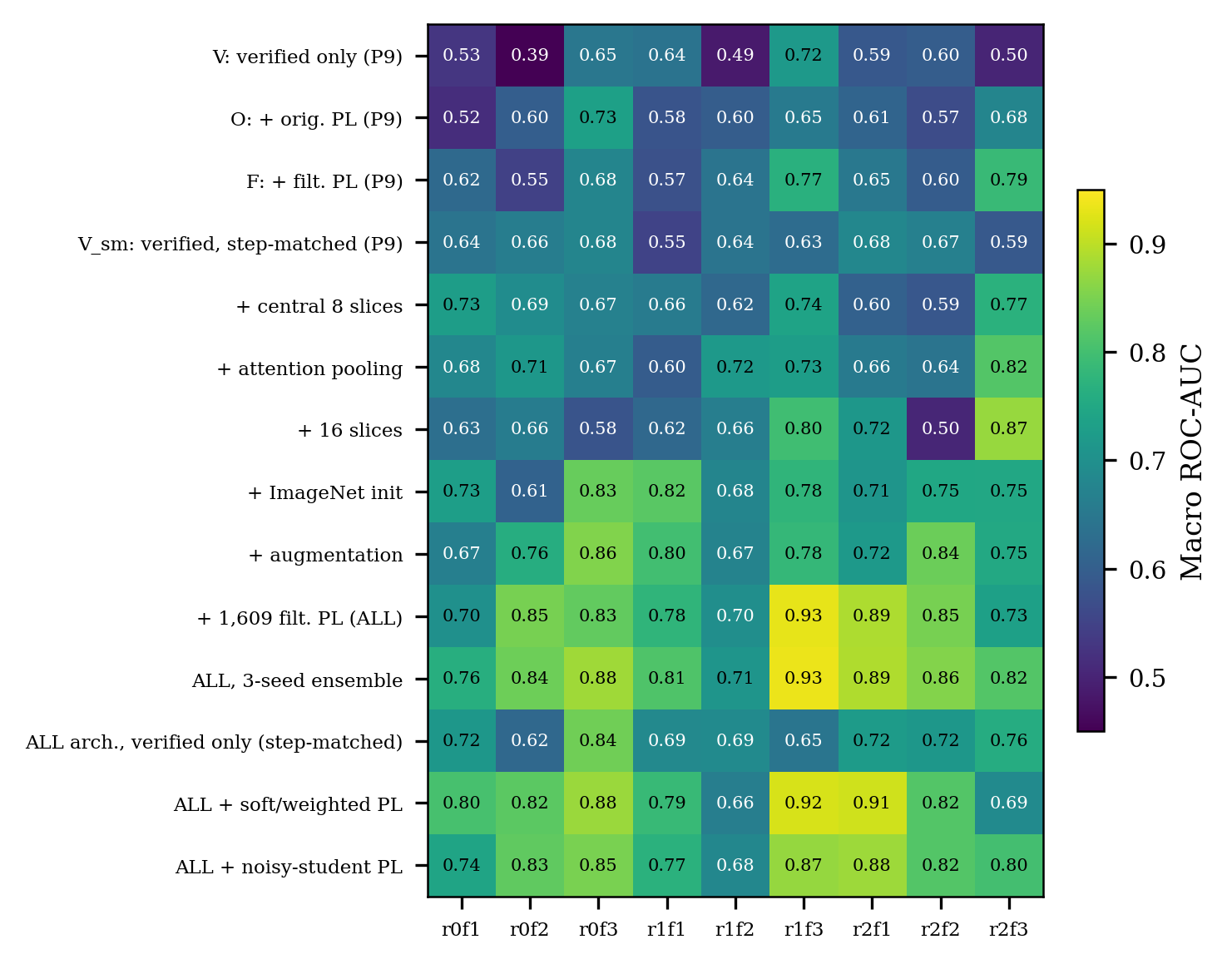}
		\caption{Macro ROC-AUC for each configuration on each of the nine fold-runs. The repeated folds reuse the same 58 verified studies; the nine columns are not independent test replications. This descriptive view highlights split-to-split variability.}
		\label{fig:perrun}
	\end{figure*}

	Table~\ref{tab:main} and Fig.~\ref{fig:perrun} summarize fold-run results. Macro AUC rose from $0.567\pm0.100$ (V) and $0.638\pm0.043$ (V$_{sm}$) through the baseline pseudo-label settings ($0.615$ for O, $0.652$ for F) to $0.740\pm0.070$ with ImageNet initialization, $0.760\pm0.066$ with augmentation and $0.806\pm0.083$ with all 1{,}609 pseudo-labeled studies. The three-seed ensemble reached $0.834\pm0.068$. Fold-run scores were highly variable: the nine single-seed ALL scores ranged from 0.697 to 0.931.
	
	\begin{table*}[t]
		\caption{ROC-AUC on held-out folds, mean $\pm$ SD over 9 fold-runs (3 repeats $\times$ 3 folds), final epoch}
		\label{tab:main}
		\centering
		\footnotesize
		\begin{tabular}{lcccc}
			\toprule
			Configuration & ACL & Medial meniscus & Effusion & Macro \\
			\midrule
			V: verified only & $0.523\pm0.126$ & $0.541\pm0.182$ & $0.637\pm0.164$ & $0.567\pm0.100$ \\
			O: + original PL (500) & $0.507\pm0.154$ & $0.569\pm0.146$ & $0.770\pm0.110$ & $0.615\pm0.065$ \\
			F: + filtered PL (500) & $0.585\pm0.131$ & $0.541\pm0.149$ & $0.829\pm0.083$ & $0.652\pm0.082$ \\
			V$_{sm}$: verified, step-matched & $0.500\pm0.061$ & $0.660\pm0.075$ & $0.753\pm0.091$ & $0.638\pm0.043$ \\
			\midrule
			C8-M: + central 8 slices & $0.572\pm0.139$ & $0.579\pm0.129$ & $0.873\pm0.087$ & $0.674\pm0.064$ \\
			C8-A: + attention pooling & $0.588\pm0.142$ & $0.605\pm0.132$ & $0.881\pm0.063$ & $0.691\pm0.063$ \\
			C16-A: + 16 slices & $0.607\pm0.182$ & $0.561\pm0.167$ & $0.847\pm0.077$ & $0.672\pm0.111$ \\
			C16-P: + ImageNet init & $0.789\pm0.064$ & $0.559\pm0.134$ & $0.872\pm0.105$ & $0.740\pm0.070$ \\
			C16-PA: + augmentation & $0.789\pm0.111$ & $0.624\pm0.092$ & $0.868\pm0.066$ & $0.760\pm0.066$ \\
			ALL: + 1{,}609 filtered PL & $0.845\pm0.109$ & $0.736\pm0.138$ & $0.837\pm0.094$ & $0.806\pm0.083$ \\
			ALL-ens: 3-seed ensemble & $0.872\pm0.107$ & $0.772\pm0.096$ & $0.857\pm0.049$ & $0.834\pm0.068$ \\
			\midrule
			ALL-V: ALL arch., verified only (step-matched) & $0.691\pm0.142$ & $0.579\pm0.073$ & $0.861\pm0.055$ & $0.710\pm0.065$ \\
			ALL-soft: soft/weighted PL & $0.872\pm0.088$ & $0.723\pm0.135$ & $0.836\pm0.075$ & $0.810\pm0.089$ \\
			ALL-NS: noisy-student PL & $0.845\pm0.083$ & $0.730\pm0.097$ & $0.836\pm0.074$ & $0.804\pm0.064$ \\
			\bottomrule
		\end{tabular}
	\end{table*}
	
	\subsection{Per-Finding Behaviour}
	In the baseline configurations ACL and medial meniscus discrimination was close to chance (fold-run means 0.500--0.585 and 0.541--0.660), and only effusion was consistently above chance. The ladder changed this picture in two steps (Fig.~\ref{fig:perrun}). Effusion reached about 0.87 as soon as central slices were used and stayed between 0.84 and 0.88 for every later variant, so it was not the limiting finding. ACL jumped from 0.607 to 0.789 with ImageNet initialization and to 0.845 with the full pseudo-label set. Medial meniscus remained the hardest finding: it stayed at 0.56--0.62 until the 1{,}609-study pseudo-label set raised it to 0.736. The ensemble gave the best values for ACL (0.872) and medial meniscus (0.772).
	
	\subsection{Pooled Out-of-Fold Estimates and Paired Comparisons}
\begin{figure}[t]
		\centering
		\includegraphics[width=\columnwidth]{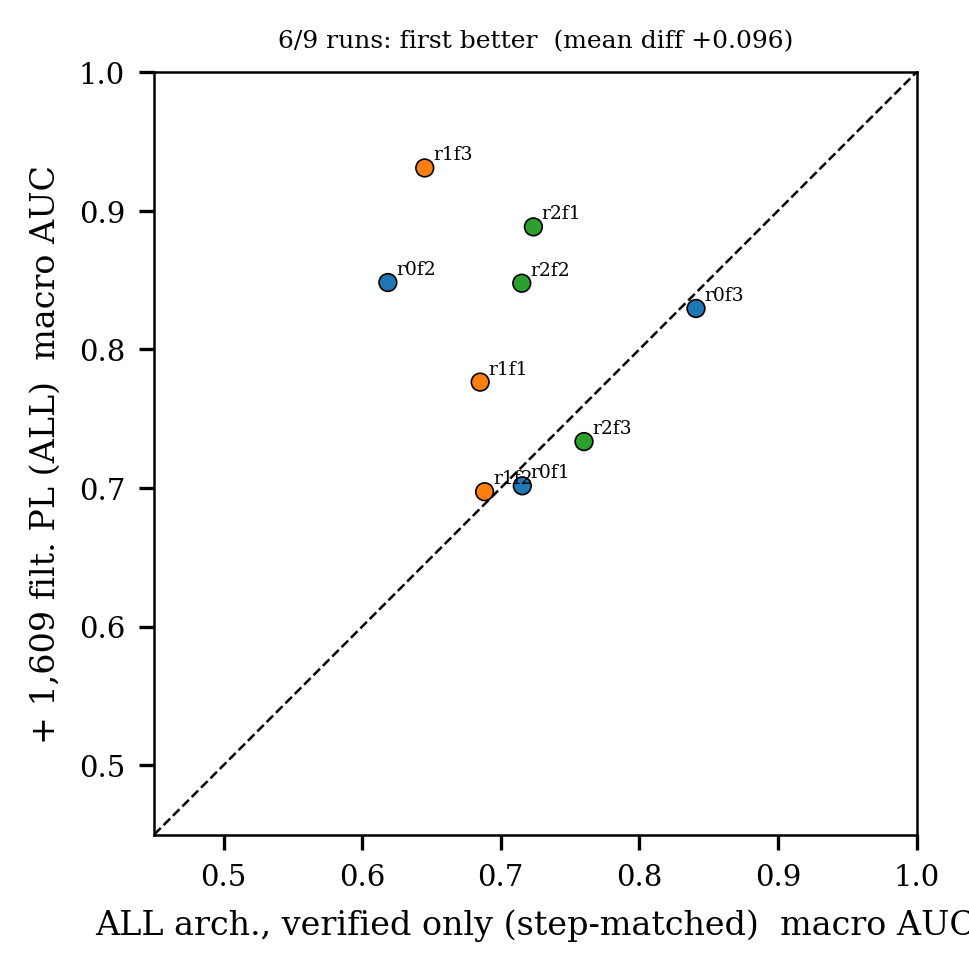}
		\caption{Paired fold-run macro AUC for ALL versus its optimizer-step-matched verified-only control ALL-V. ALL was higher in 6/9 runs, with a mean per-run difference of $+0.096$; the pooled out-of-fold difference is $+0.106$ in Table~\ref{tab:paired}. The repeated folds reuse the same studies and are not independent replications.}
		\label{fig:pairedcontrol}
	\end{figure}

	Pooling predictions across folds within each repeat gave the macro AUCs in Table~\ref{tab:pooled}, together with bootstrap intervals; the ordering matches the fold-run results. Table~\ref{tab:paired} reports all 12 comparisons; Fig.~\ref{fig:pairedcontrol} visualizes the central ALL-versus-ALL-V control comparison. Intervals that exclude zero were:
	\begin{itemize}
		\item the C16-A to C16-P transfer-learning configuration change: $+0.115$ [0.041, 0.185];
		\item the full pseudo-label set over augmentation alone: $+0.060$ [0.007, 0.114];
		\item the full pseudo-label set over its step-matched verified-only control: $+0.106$ [0.039, 0.176];
		\item the ensemble over F and over V$_{sm}$ (cumulative gains: $+0.205$ [0.122, 0.286] and $+0.210$ [0.111, 0.306]).
	\end{itemize}
	Central slices ($+0.032$), attention pooling ($0.000$), 16 slices ($-0.030$), augmentation ($+0.007$), soft weighting ($-0.001$) and noisy-student training ($-0.014$) all had intervals that include zero. The ensemble over ALL was positive in 8 of 9 runs ($+0.028$ per run) with a pooled interval that just includes zero ($[-0.003, 0.042]$).
	
	\begin{table*}[t]
		\caption{Pooled out-of-fold ROC-AUC, mean $\pm$ SD over 3 repeats, and 95\% bootstrap interval for macro AUC}
		\label{tab:pooled}
		\centering
		\footnotesize
		\begin{tabular}{lccccc}
			\toprule
			Config. & ACL & MM & Eff. & Macro & Macro 95\% CI \\
			\midrule
			V & $0.522\pm0.046$ & $0.516\pm0.051$ & $0.551\pm0.039$ & $0.530\pm0.024$ & [0.466, 0.595] \\
			O & $0.524\pm0.047$ & $0.557\pm0.008$ & $0.729\pm0.122$ & $0.603\pm0.028$ & [0.533, 0.669] \\
			F & $0.570\pm0.024$ & $0.548\pm0.025$ & $0.736\pm0.111$ & $0.618\pm0.032$ & [0.556, 0.682] \\
			V$_{sm}$ & $0.505\pm0.014$ & $0.599\pm0.012$ & $0.735\pm0.054$ & $0.613\pm0.021$ & [0.549, 0.672] \\
			\midrule
			C8-M & $0.562\pm0.028$ & $0.581\pm0.044$ & $0.808\pm0.032$ & $0.650\pm0.007$ & [0.585, 0.713] \\
			C8-A & $0.568\pm0.066$ & $0.590\pm0.045$ & $0.791\pm0.065$ & $0.650\pm0.038$ & [0.591, 0.710] \\
			C16-A & $0.598\pm0.071$ & $0.541\pm0.026$ & $0.718\pm0.046$ & $0.619\pm0.036$ & [0.556, 0.683] \\
			C16-P & $0.783\pm0.010$ & $0.577\pm0.059$ & $0.847\pm0.038$ & $0.736\pm0.021$ & [0.665, 0.799] \\
			C16-PA & $0.770\pm0.046$ & $0.619\pm0.021$ & $0.837\pm0.011$ & $0.742\pm0.005$ & [0.670, 0.804] \\
			ALL & $0.832\pm0.068$ & $0.749\pm0.018$ & $0.827\pm0.041$ & $0.803\pm0.023$ & [0.739, 0.858] \\
			ALL-ens & $0.868\pm0.025$ & $0.762\pm0.012$ & $0.841\pm0.007$ & $0.824\pm0.013$ & [0.759, 0.884] \\
			\midrule
			ALL-V & $0.684\pm0.080$ & $0.559\pm0.018$ & $0.846\pm0.012$ & $0.697\pm0.030$ & [0.643, 0.748] \\
			ALL-soft & $0.854\pm0.035$ & $0.741\pm0.024$ & $0.809\pm0.036$ & $0.802\pm0.030$ & [0.736, 0.861] \\
			ALL-NS & $0.824\pm0.018$ & $0.717\pm0.044$ & $0.824\pm0.029$ & $0.789\pm0.024$ & [0.716, 0.853] \\
			\bottomrule
		\end{tabular}
	\end{table*}
	
	\begin{table*}[t]
		\caption{Paired differences in macro ROC-AUC. Per-run: mean, SD and number of runs (of 9) in which the first configuration was better. Bootstrap: pooled out-of-fold difference with 95\% interval. Intervals excluding zero are marked with an asterisk}
		\label{tab:paired}
		\centering
		\footnotesize
		\begin{tabular}{lcccc}
			\toprule
			Comparison (A $-$ B) & Mean diff. & SD & A better & Bootstrap diff. [95\% CI] \\
			\midrule
			C8-M $-$ F & 0.023 & 0.070 & 3/9 & 0.032 [$-0.020$, 0.083] \\
			C8-A $-$ C8-M & 0.017 & 0.053 & 5/9 & $-0.000$ [$-0.033$, 0.032] \\
			C16-A $-$ C8-A & $-0.020$ & 0.074 & 4/9 & $-0.030$ [$-0.071$, 0.007] \\
			C16-P $-$ C16-A & 0.068 & 0.137 & 5/9 & 0.115 [0.041, 0.185]$^*$ \\
			C16-PA $-$ C16-P & 0.020 & 0.064 & 6/9 & 0.007 [$-0.027$, 0.040] \\
			ALL $-$ C16-PA & 0.046 & 0.074 & 6/9 & 0.060 [0.007, 0.114]$^*$ \\
			ALL-ens $-$ ALL & 0.028 & 0.031 & 8/9 & 0.021 [$-0.003$, 0.042] \\
			ALL $-$ ALL-V & 0.096 & 0.115 & 6/9 & 0.106 [0.039, 0.176]$^*$ \\
			ALL-ens $-$ F & 0.182 & 0.090 & 9/9 & 0.205 [0.122, 0.286]$^*$ \\
			ALL-ens $-$ V$_{sm}$ & 0.196 & 0.071 & 9/9 & 0.210 [0.111, 0.306]$^*$ \\
			ALL-soft $-$ ALL & 0.004 & 0.048 & 4/9 & $-0.001$ [$-0.026$, 0.022] \\
			ALL-NS $-$ ALL & $-0.002$ & 0.039 & 3/9 & $-0.014$ [$-0.038$, 0.011] \\
			\bottomrule
		\end{tabular}
	\end{table*}
	
	\subsection{Do Pseudo-Labels Help Once the Model Is Stronger?}
	The step-matched control with the strong architecture (ALL-V, $0.710\pm0.065$) answers the question left open by the baseline experiments. ALL exceeded it by $0.096$ per run ($0.106$ pooled, interval excluding zero), although ALL was better in only 6 of 9 runs. The gain was concentrated in ACL ($0.845$ vs.\ $0.691$) and medial meniscus ($0.736$ vs.\ $0.579$); effusion was not improved ($0.837$ vs.\ $0.861$). ALL-V also performed better than the weak baselines (0.710 vs.\ 0.638 for V$_{sm}$), which shows that part of the ladder's gain comes from the architecture and initialization independently of pseudo-labels. With the weak architecture, 500 pseudo-labeled studies could not be distinguished from longer training on verified data (F $-$ V$_{sm}$ was small in our baseline comparison), whereas with the strong architecture and 1{,}609 studies they could. We cannot separate the effect of the larger pseudo-label set from that of the stronger architecture, because the two changed together relative to the baselines.
	
	\subsection{Pseudo-Label Variants and Ensembling}
	Neither soft weighted targets (0.810, $+0.004$ per run) nor the noisy-student teacher-agreement filter (0.804, $-0.002$) improved on plain filtered pseudo-labels, and both pooled intervals were centered near zero. The three-seed ensemble was better than the single-seed model in 8 of 9 runs with a mean gain of 0.028 and the smallest SD among the paired differences (0.031), but its pooled interval touches zero and it uses three times the training compute.
	
	\subsection{Sensitivity Analysis Excluding the Audit Studies}
	To gauge dependence on the 18 audit studies that informed the filter, pooled out-of-fold AUC was recomputed on the remaining 40 studies (Table~\ref{tab:sens}). The ordering of the ladder was preserved: macro AUC rose from 0.524 (V) and 0.570 (V$_{sm}$) to 0.771 with ImageNet initialization, 0.833 for ALL and 0.848 for the ensemble, and ALL-V reached 0.686. The advantage of F over O visible in Table~\ref{tab:main} disappears on this subset (0.634 vs.\ 0.647), consistent with part of the baseline filtering benefit being specific to the audited studies. With 40 studies and three repeats, differences of this size are within noise.
	
	\begin{table}[t]
		\caption{Pooled out-of-fold macro ROC-AUC excluding the 18 audit studies ($n=40$), mean $\pm$ SD over 3 repeats, with per-finding values}
		\label{tab:sens}
		\centering
		\footnotesize
		\setlength{\tabcolsep}{2.5pt}
		\begin{tabular}{lcccc}
			\toprule
			Config. & ACL & MM & Eff. & Macro \\
			\midrule
			V & $0.535$ & $0.534$ & $0.503$ & $0.524\pm0.069$ \\
			O & $0.545$ & $0.568$ & $0.827$ & $0.647\pm0.014$ \\
			F & $0.528$ & $0.516$ & $0.857$ & $0.634\pm0.005$ \\
			V$_{sm}$ & $0.440$ & $0.585$ & $0.685$ & $0.570\pm0.053$ \\
			C8-M & $0.537$ & $0.548$ & $0.873$ & $0.653\pm0.044$ \\
			C8-A & $0.572$ & $0.530$ & $0.839$ & $0.647\pm0.030$ \\
			C16-A & $0.584$ & $0.492$ & $0.819$ & $0.632\pm0.041$ \\
			C16-P & $0.789$ & $0.592$ & $0.932$ & $0.771\pm0.014$ \\
			C16-PA & $0.775$ & $0.608$ & $0.903$ & $0.762\pm0.009$ \\
			ALL & $0.820$ & $0.759$ & $0.919$ & $0.833\pm0.019$ \\
			ALL-ens & $0.853$ & $0.762$ & $0.930$ & $0.848\pm0.011$ \\
			ALL-V & $0.677$ & $0.479$ & $0.903$ & $0.686\pm0.069$ \\
			ALL-soft & $0.830$ & $0.758$ & $0.916$ & $0.835\pm0.026$ \\
			ALL-NS & $0.809$ & $0.708$ & $0.935$ & $0.817\pm0.010$ \\
			\bottomrule
		\end{tabular}
	\end{table}
	
	\subsection{Qualitative Error and Attribution Inspection}
\begin{figure*}[t]
		\centering
		\includegraphics[width=0.94\textwidth]{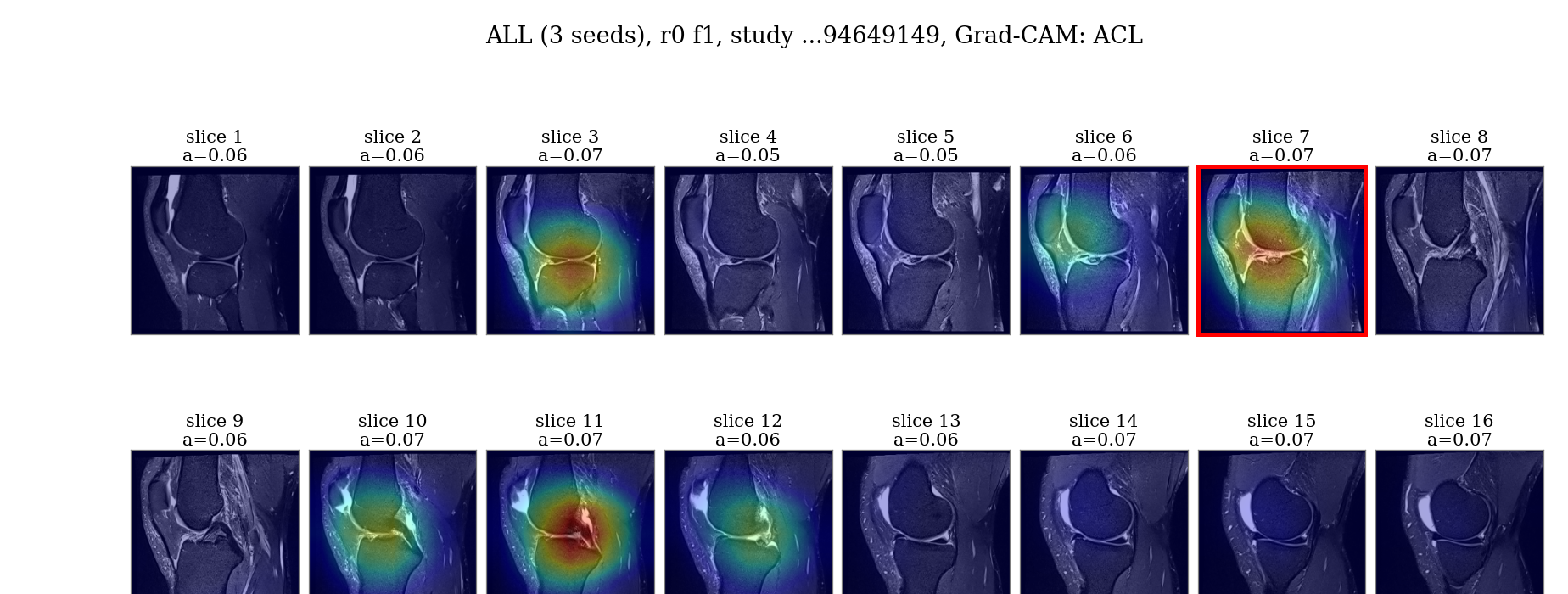}
		\caption{Illustrative ensemble case with Grad-CAM overlays for ACL. The verified ACL label is negative while the model score is 0.65; the verified medial-meniscus label is also negative despite a score of 0.85. The case is shown to expose a failure mode, not to validate explanation fidelity or diagnostic utility. Slice attention weights are near-uniform and do not by themselves demonstrate lesion localization.}
		\label{fig:gradcam}
	\end{figure*}

	Figure~\ref{fig:gradcam} shows one illustrative held-out study from the three-seed ensemble. The model assigns an ACL score of 0.65 despite a verified-negative ACL label, and a medial-meniscus score of 0.85 despite a verified-negative label; effusion is scored 1.00 with a verified-positive label. This is an example of high-scoring false positives, not evidence of clinical localization. The Grad-CAM overlay \cite{selvaraju2017gradcam} and the associated slice-attention weights are qualitative diagnostics only: neither establishes that the network relied on the anatomically correct lesion, and the attention weights are close to uniform across slices. Scores are uncalibrated and must not be interpreted as clinical probabilities.

	\section{Discussion}
	\textbf{What mattered.} Three observations stand out. First, the C16-A to C16-P transfer-learning configuration change was the largest resolved ablation step, with the gain concentrated in ACL. Because this change also altered grayscale-to-RGB handling and normalization, the result should not be attributed to pretrained weights alone. Second, once initialization was fixed, the 1{,}609-study pseudo-label set improved discrimination of ACL and medial meniscus beyond what the same architecture reached with verified data alone and an equal optimizer budget. Third, several components often assumed to help (attention pooling, more slices, augmentation, soft targets and teacher-agreement filtering) produced no measurable change at this sample size.
	
	\textbf{Optimizer budget remains a confounder.} In the baseline experiments a fixed number of epochs gave the verified-only model only a few dozen updates, and matching steps removed most of the apparent pseudo-label gain. We therefore used step-matched verified-only controls for both architectures. The matched control trains 38--39 studies for 248 epochs and was not tuned. Exploratory training curves in Supplementary Fig. S1 show very low training loss without a commensurate held-out gain, consistent with overfitting; a better-regularized or early-stopped verified-only model might narrow the gap. The $0.106$ difference should therefore be read as a gap against this specific control.
	
	\textbf{Which findings are learnable?} Effusion is a diffuse, high-contrast finding and was learned from the verified data and a few hundred weak labels; extra pseudo-labels did not help it. For ACL and medial meniscus the combination of a pretrained encoder and many weak labels was needed. Medial meniscus remains the weakest finding and the one with the largest uncertainty across runs. Plausible but untested reasons include the use of a single sagittal series, slice sampling that may miss small lesions, noisier extractor output for subtle findings and very small evaluation folds.
	
	\textbf{Pseudo-label refinements.} The filtering policy and the noisy-student rule rely on the same weak signal as the labels themselves. Down-weighting or agreement filtering did not change results, which suggests that at this scale label noise was not the dominant limitation, or that our simple rules were not sensitive enough to separate good from bad pseudo-labels. We did not test other noise-robust losses.
	
	\textbf{Implications.} Report-derived labels are inexpensive and, in this experiment, were associated with better ACL and meniscus discrimination than the particular verified-only control using the same overall architecture. However, the evidence is exploratory: all variants were retained, but the choice of components was informed by near-chance baseline results on the same folds, and the data cannot show that the same gains would appear on independent studies. More verified studies, patient-level splits, multi-plane inputs, self-supervised pretraining on the unlabeled studies and an expert-reviewed pseudo-label audit are natural next steps.
	
	\section{Limitations}
	\label{sec:limits}
	\begin{itemize}
		\item \textbf{Filter development and evaluation are not independent.} The base extraction rules were fixed before the audit, but the conservative filter was designed after inspecting four disagreements in the 18-study audit. Those studies also belong to the cross-validation population. Per-fold training and held-out studies are disjoint, but this history means the results are not an independent evaluation of the filtering policy; excluding the audit studies only partially mitigates this concern.
		\item \textbf{Researcher degrees of freedom.} The variants were selected after near-chance baseline results were observed on this cohort. All reported variants are retained, but the experiment is exploratory rather than a fully independent, prospectively specified evaluation.
		\item \textbf{Multiple comparisons.} Twelve paired comparisons are reported without multiplicity correction. Bootstrap intervals should be read as exploratory, particularly because the design was informed by earlier results on the same cohort.
		\item \textbf{Cumulative design.} Rungs are added in a fixed order, so effects are conditional on earlier rungs. The step from C16-PA to ALL changes both the amount of pseudo-labeled data and the number of optimizer steps (408 to 1{,}236); only ALL versus ALL-V is step-matched.
		\item \textbf{Small sample.} Held-out folds contain about 19--20 studies. Per-label AUCs, especially for ACL and meniscus, are highly variable (single-seed ALL macro AUC ranged from 0.697 to 0.931 across runs). Repeats reuse the same 58 studies, so SDs and intervals understate uncertainty.
		\item \textbf{No patient or site identifiers.} Folds are study-level; patient-level leakage cannot be excluded.
		\item \textbf{Weak-label quality and language coverage.} Extraction quality was estimated on only 18 studies. The extractor explicitly includes English, Spanish and French rules, but language-stratified coverage and accuracy are not reported, nor is the treatment of unsupported languages fully quantified. No clinician independently audited the full pseudo-label pool, and its full positive/negative/unknown composition is not reported.
		\item \textbf{Fixed design choices.} The central-slice fraction (0.6), augmentation strengths, soft-label values (0.9/0.1, weight 0.5), the noisy-student agreement rule and the epoch count were fixed a priori and not tuned, so the null results for those components do not show that tuned versions would not help.
		\item \textbf{Ensemble and teacher.} The three-seed ensemble uses identical training data and three times the compute. The noisy-student teacher is trained only on the fold-training split.
		\item \textbf{Pooled AUC} combines predictions from models trained on different folds.
		\item \textbf{Uncalibrated scores and qualitative explanations.} Outputs are uncalibrated scores, not clinical probabilities. The Grad-CAM illustration is a single case and includes false-positive ACL and meniscus scores; it cannot establish faithful localization or clinical usefulness.
	\end{itemize}
	
	\section{Conclusion}
	In exploratory repeated study-level cross-validation on 58 verified knee MRI studies, the full pseudo-label configuration achieved fold-run mean macro ROC-AUC $0.806\pm0.083$ (pooled out-of-fold macro AUC $0.803$), compared with $0.697$ pooled macro AUC for the verified-only control matched for optimizer steps. Their pooled difference was $+0.106$ (95\% bootstrap interval $[0.039,0.176]$), mainly reflecting ACL and medial-meniscus discrimination; effusion was not improved. The largest resolved ablation step was the ImageNet transfer-learning configuration, although it changed input handling and normalization as well as initialization. Attention pooling, additional slices, augmentation, soft weighting and noisy-student filtering showed no resolvable benefit in this setup. Because the filter was informed by audit errors from studies in the cross-validation population, the verified set is small, and patient-level independence could not be confirmed, these results should be treated as exploratory rather than independent-test performance. Confirmation requires more verified studies, a frozen filtering policy, patient-level or otherwise defensible grouping, and an untouched evaluation cohort.
	
	\section*{Reproducibility and Ethics}
	The project code and experiment notebooks are hosted at \url{https://github.com/HardikLovesTech/RSNA-knee-abnormality-detection}. The fold-assignment hash used for these experiments is \texttt{bb6ad1db18ae334f}. Full reproduction requires a versioned release containing the exact code revision, run manifest, per-run predictions and checkpoint identifiers; the public repository link is provided as the project entry point and does not itself guarantee that all of these artifacts are included. The study uses a public competition dataset under its terms of use. The system is a research prototype and must not be used for clinical decisions.


\begin{thebibliography}{00}
		\bibitem{rsna_knee} Radiological Society of North America, ``RSNA Knee Abnormality Detection AI Challenge (2026).'' [Online]. Available: \url{https://www.rsna.org/artificial-intelligence/ai-image-challenge/knee-mri-ai-challenge}. Accessed: Oct. 28, 2026.
		\bibitem{bien2018mrnet} N. Bien \emph{et al.}, ``Deep-learning-assisted diagnosis for knee magnetic resonance imaging: Development and retrospective validation of MRNet,'' \emph{PLOS Med.}, vol. 15, no. 11, p. e1002699, 2018.
		\bibitem{wang2017chestxray8} X. Wang \emph{et al.}, ``ChestX-ray8: Hospital-scale chest X-ray database and benchmarks on weakly-supervised classification and localization of common thorax diseases,'' in \emph{Proc. IEEE CVPR}, 2017, pp. 2097--2106.
		\bibitem{irvin2019chexpert} J. Irvin \emph{et al.}, ``CheXpert: A large chest radiograph dataset with uncertainty labels and expert comparison,'' in \emph{Proc. AAAI}, 2019, pp. 590--597.
		\bibitem{smit2020chexbert} A. Smit \emph{et al.}, ``CheXbert: Combining automatic labelers and expert annotations for accurate radiology report labeling using BERT,'' in \emph{Proc. EMNLP}, 2020, pp. 1500--1519.
		\bibitem{ratner2017snorkel} A. Ratner \emph{et al.}, ``Snorkel: Rapid training data creation with weak supervision,'' \emph{Proc. VLDB Endow.}, vol. 11, no. 3, pp. 269--282, 2017.
		\bibitem{lee2013pseudo} D.-H. Lee, ``Pseudo-label: The simple and efficient semi-supervised learning method for deep neural networks,'' in \emph{Workshop on Challenges in Representation Learning, ICML}, 2013.
		\bibitem{xie2020noisystudent} Q. Xie, M.-T. Luong, E. Hovy, and Q. V. Le, ``Self-training with noisy student improves ImageNet classification,'' in \emph{Proc. IEEE CVPR}, 2020, pp. 10687--10698.
		\bibitem{natarajan2013noisy} N. Natarajan, I. S. Dhillon, P. Ravikumar, and A. Tewari, ``Learning with noisy labels,'' in \emph{Proc. NeurIPS}, 2013, pp. 1196--1204.
		\bibitem{deng2009imagenet} J. Deng \emph{et al.}, ``ImageNet: A large-scale hierarchical image database,'' in \emph{Proc. IEEE CVPR}, 2009, pp. 248--255.
		\bibitem{raghu2019transfusion} M. Raghu, C. Zhang, J. Kleinberg, and S. Bengio, ``Transfusion: Understanding transfer learning for medical imaging,'' in \emph{Proc. NeurIPS}, 2019.
		\bibitem{ilse2018attention} M. Ilse, J. M. Tomczak, and M. Welling, ``Attention-based deep multiple instance learning,'' in \emph{Proc. ICML}, 2018, pp. 2127--2136.
		\bibitem{lakshminarayanan2017ensembles} B. Lakshminarayanan, A. Pritzel, and C. Blundell, ``Simple and scalable predictive uncertainty estimation using deep ensembles,'' in \emph{Proc. NeurIPS}, 2017.
		\bibitem{varoquaux2018cv} G. Varoquaux, ``Cross-validation failure: Small sample sizes lead to large error bars,'' \emph{NeuroImage}, vol. 180, pp. 68--77, 2018.
		\bibitem{he2016resnet} K. He, X. Zhang, S. Ren, and J. Sun, ``Deep residual learning for image recognition,'' in \emph{Proc. IEEE CVPR}, 2016, pp. 770--778.
		\bibitem{loshchilov2019adamw} I. Loshchilov and F. Hutter, ``Decoupled weight decay regularization,'' in \emph{Proc. ICLR}, 2019.
		\bibitem{micikevicius2018mixed} P. Micikevicius \emph{et al.}, ``Mixed precision training,'' in \emph{Proc. ICLR}, 2018.
		\bibitem{paszke2019pytorch} A. Paszke \emph{et al.}, ``PyTorch: An imperative style, high-performance deep learning library,'' in \emph{Proc. NeurIPS}, 2019.
		\bibitem{selvaraju2017gradcam} R. R. Selvaraju \emph{et al.}, ``Grad-CAM: Visual explanations from deep networks via gradient-based localization,'' in \emph{Proc. IEEE International Conference on Computer Vision (ICCV)}, 2017, pp. 618--626.
	\end{thebibliography}
\end{document}